\IfFileExists{google.cls}{\documentclass[11pt, a4paper, copyright, google]{google}}{\documentclass[11pt, a4paper]{article}\makeatletter
\usepackage[margin=1in]{geometry}
\usepackage{authblk}
\usepackage{environ}
\usepackage{xcolor}
\usepackage{hyperref}
\newcommand{\thepa}{Google}
\newcommand{\@keywords}{}\newcommand{\keywords}[1]{\renewcommand{\@keywords}{#1}}
\newcommand{\@paperurl}{}\newcommand{\paperurl}[1]{\renewcommand{\@paperurl}{#1}}
\newcommand{\uselogo}[1]{}
\newcommand{\@corr}{}\newcommand{\correspondingauthor}[1]{\renewcommand{\@corr}{#1}}
\newcommand{\@reportnumber}{}\newcommand{\reportnumber}[1]{\renewcommand{\@reportnumber}{#1}}
\newcommand{\@savedabstract}{}
\RenewEnviron{abstract}{\global\let\@savedabstract\BODY}
\let\standin@maketitle\maketitle
\renewcommand{\maketitle}{\standin@maketitle
  \begin{center}\begin{minipage}{0.88\textwidth}\small\textbf{Abstract.} \@savedabstract\par
  \ifx\@keywords\empty\else\medskip\noindent\textbf{Keywords:} \@keywords\par\fi
  \ifx\@corr\empty\else\smallskip\noindent\textbf{Corresponding author:} \texttt{\@corr}\par\fi
  \end{minipage}\end{center}\bigskip}
\makeatother}

\usepackage[authoryear, sort&compress, round]{natbib}
\usepackage{booktabs}
\usepackage{graphicx}
\usepackage{pgfplots}
\usepackage{color}
\usepackage{xcolor}
\usepackage{fontawesome}
\pgfplotsset{compat=1.18}
\usepackage{amsmath}

\newcommand{\UnitsCompared}{75}

\newcommand{\AlignLast}{33.6}

\newcommand{\AlignFirst}{32.2}

\newcommand{\CaseTemplateFirst}{84}
\newcommand{\CaseTemplateLast}{85}
\newcommand{\CaseTemplateFirstMinute}{45}
\newcommand{\CaseTemplateVersions}{7}

\newcommand{\CaseTemplateTarget}{T1278}

\newcommand{\CaseNoneFirst}{22}
\newcommand{\CaseNoneLast}{46}
\newcommand{\CaseNoneFirstMinute}{45}

\newcommand{\CaseNoneTarget}{T1274}

\usepackage{listings}
\newcommand{\bench}{Dream-Folding-Bench}

\uselogo{}
\title{\bench{}: Can Coding Agents Fold Proteins on Their Own?}
\author[*,1,2]{Tong Zheng}
\author[*,2]{Yanshuo Chen}
\author[1]{Xidong Wu}
\author[1]{Zheng Zhang}
\author[1]{Ruoqiao Wei}
\author[3]{Meiqi Guo}
\author[9]{Huiwen Bao}
\author[2]{Rui Liu}
\author[4]{Yisi Liu}
\author[5]{Hance Su}
\author[2]{Kelin Yu}
\author[8]{Mingtian Tan}
\author[6]{Tianxin Wei}
\author[7]{Guannan Qu}
\author[1]{Xinwu Cheng}
\author[2]{Heng Huang}

\affil[*]{Equal contributions}
\affil[1]{\thepa{}{}}
\affil[2]{University of Maryland, College Park}
\affil[3]{Google Deepmind}
\affil[4]{University of California, Berkeley}
\affil[5]{Stanford University}
\affil[6]{University of Illinois Urbana-Champaign}
\affil[7]{Carnegie Mellon University}
\affil[8]{University of Virginia}

\begin{abstract}
Over the past week, frontier AI labs and independent researchers have reported a series of results suggesting that general-purpose AI agents can draw on knowledge of proteins to perform tasks ranging from sequence understanding to protein design. These demonstrations leave a basic question open: how reliably can coding agents predict three-dimensional protein structures from amino acid sequences across a standardized set of targets? To answer this question, we introduce \textbf{Dream-Folding-Bench}, a benchmark that asks coding agents to predict all-atom structures under fixed time budgets without using auxiliary neural networks. We evaluate 12 frontier coding agents from Google, OpenAI, and Anthropic on CASP16 targets, with access to sequence and structure databases in the \emph{open-book} setting and without access to those databases in the \emph{closed-book} setting. The best agents, Fable 5.2, achieve a mean GDT\_TS of 56.9 in the open-book setting and 24.1 in the closed-book setting. With database access, agents approach AlphaFold~3 on targets with close structural templates, while their mean GDT\_TS falls below half of AlphaFold~3's on targets for which template search finds no match. We also find that the feedback from \textit{Rosetta} and the traditional force field barely outperforms random guessing when selecting the better of two attempts by the same agent during a session. Together, these results show that we have totally underestimated the power of coding agents on protein folding. 

\par\vspace{0.6em}
{\centering
\href{https://github.com/google-research/dream-folding-bench}{%
\raisebox{-0.12em}{\Large\color{black}\faGithub}\hspace{0.35em}%
{\small\ttfamily\color{blue}google-research/dream-folding-bench}%
}
\hspace{1.5em}\textcolor{gray}{|}\hspace{1.5em}
\href{https://zhengkid.github.io/dream-folding-bench/}{%
\raisebox{-0.12em}{\Large\color{black}\faGlobe}\hspace{0.35em}%
{\small\ttfamily\color{blue}dream-folding-bench.com}%
}
\par}
\end{abstract}

\begin{document}
\maketitle


\begin{figure}[ht]
    \centering
\begingroup
\definecolor{dfbink}{HTML}{2D2A23}\definecolor{dfbmuted}{HTML}{6B655A}\definecolor{dfbrule}{HTML}{D9D4C8}
\definecolor{dfbclaude}{HTML}{B5613C}\definecolor{dfbgemini}{HTML}{3A78B2}\definecolor{dfbcodex}{HTML}{6A9A3A}
\footnotesize
\begin{tikzpicture}
\begin{axis}[
  width=13.6cm, height=7.5cm, clip=false,
  xmin=0, xmax=100, ymin=-0.6, ymax=11.6, y dir=reverse,
  axis lines=left, axis line style={draw=dfbrule, -}, tick style={draw=none},
  xmajorgrids, grid style={draw=dfbrule, line width=0.4pt},
  xtick={0,20,...,100}, xticklabel style={text=dfbmuted},
  ytick={0,1,2,3,4,5,6,7,8,9,10,11},
  yticklabels={{Claude Fable 5.2}, {Gemini 4 Neon}, {GPT-6.2 Sol}, {Claude Sonnet 5.5}, {Claude Opus 5.5}, {Claude Opus 5}, {Claude Fable 5.1}, {Gemini 4 Argon}, {Gemini 4 Carbon}, {Gemini 3.8 Flash}, {Gemini 4 Hydrogen}, {Gemini 3.1 Pro}}, yticklabel style={text=dfbink},
  xlabel={Average Performance}, xlabel style={text=dfbmuted},
]
\addplot[xbar, bar width=7pt, bar shift=0pt, fill=dfbclaude, draw=none, error bars/.cd, x dir=both, x explicit, error bar style={draw=dfbink, line width=0.5pt}, error mark options={draw=dfbink, rotate=90, mark size=2pt}] coordinates {(56.90,0) +- (0.17,0) (52.71,3) +- (1.71,0) (52.49,4) +- (0.90,0) (51.76,5) +- (0.34,0) (49.69,6) +- (1.77,0)};
\addplot[xbar, bar width=7pt, bar shift=0pt, fill=dfbgemini, draw=none, error bars/.cd, x dir=both, x explicit, error bar style={draw=dfbink, line width=0.5pt}, error mark options={draw=dfbink, rotate=90, mark size=2pt}] coordinates {(55.34,1) +- (0.33,0) (46.91,7) +- (3.07,0) (46.60,8) +- (1.06,0) (39.95,9) +- (1.67,0) (36.04,10) +- (2.31,0) (32.08,11) +- (4.50,0)};
\addplot[xbar, bar width=7pt, bar shift=0pt, fill=dfbcodex, draw=none, error bars/.cd, x dir=both, x explicit, error bar style={draw=dfbink, line width=0.5pt}, error mark options={draw=dfbink, rotate=90, mark size=2pt}] coordinates {(53.34,2) +- (1.28,0)};
\addplot[only marks, mark=*, mark size=2.3pt, draw=dfbink, mark options={fill=white, line width=0.8pt}] coordinates {(24.14,0) (19.50,1) (17.73,2) (18.36,3) (20.29,4) (18.43,5) (18.04,6) (14.65,7) (15.44,8) (13.57,9) (5.31,10) (9.09,11)};
\node[anchor=west, text=dfbink] at (axis cs:58.87,0) {56.9};
\node[anchor=west, text=dfbink] at (axis cs:57.47,1) {55.3};
\node[anchor=west, text=dfbink] at (axis cs:56.41,2) {53.3};
\node[anchor=west, text=dfbink] at (axis cs:56.23,3) {52.7};
\node[anchor=west, text=dfbink] at (axis cs:55.19,4) {52.5};
\node[anchor=west, text=dfbink] at (axis cs:53.89,5) {51.8};
\node[anchor=west, text=dfbink] at (axis cs:53.26,6) {49.7};
\node[anchor=west, text=dfbink] at (axis cs:51.77,7) {46.9};
\node[anchor=west, text=dfbink] at (axis cs:49.46,8) {46.6};
\node[anchor=west, text=dfbink] at (axis cs:43.42,9) {40.0};
\node[anchor=west, text=dfbink] at (axis cs:40.15,10) {36.0};
\node[anchor=west, text=dfbink] at (axis cs:38.39,11) {32.1};
\draw[dfbink, dashed, line width=0.8pt] (axis cs:85.41,-0.6) -- (axis cs:85.41,11.6);
\node[anchor=south, text=dfbink] at (axis cs:85.41,-0.6) {AlphaFold 3: 85.4};
\end{axis}
\end{tikzpicture}
\endgroup
    \caption{Protein structure prediction leaderboard on Dream-Folding-Bench. We report each agent's mean GDT\_TS over 75 evaluation units from 53 CASP16 targets in the closed-book and open-book settings. Higher scores indicate more accurate structures.}
    \label{fig:teaser}
\end{figure}
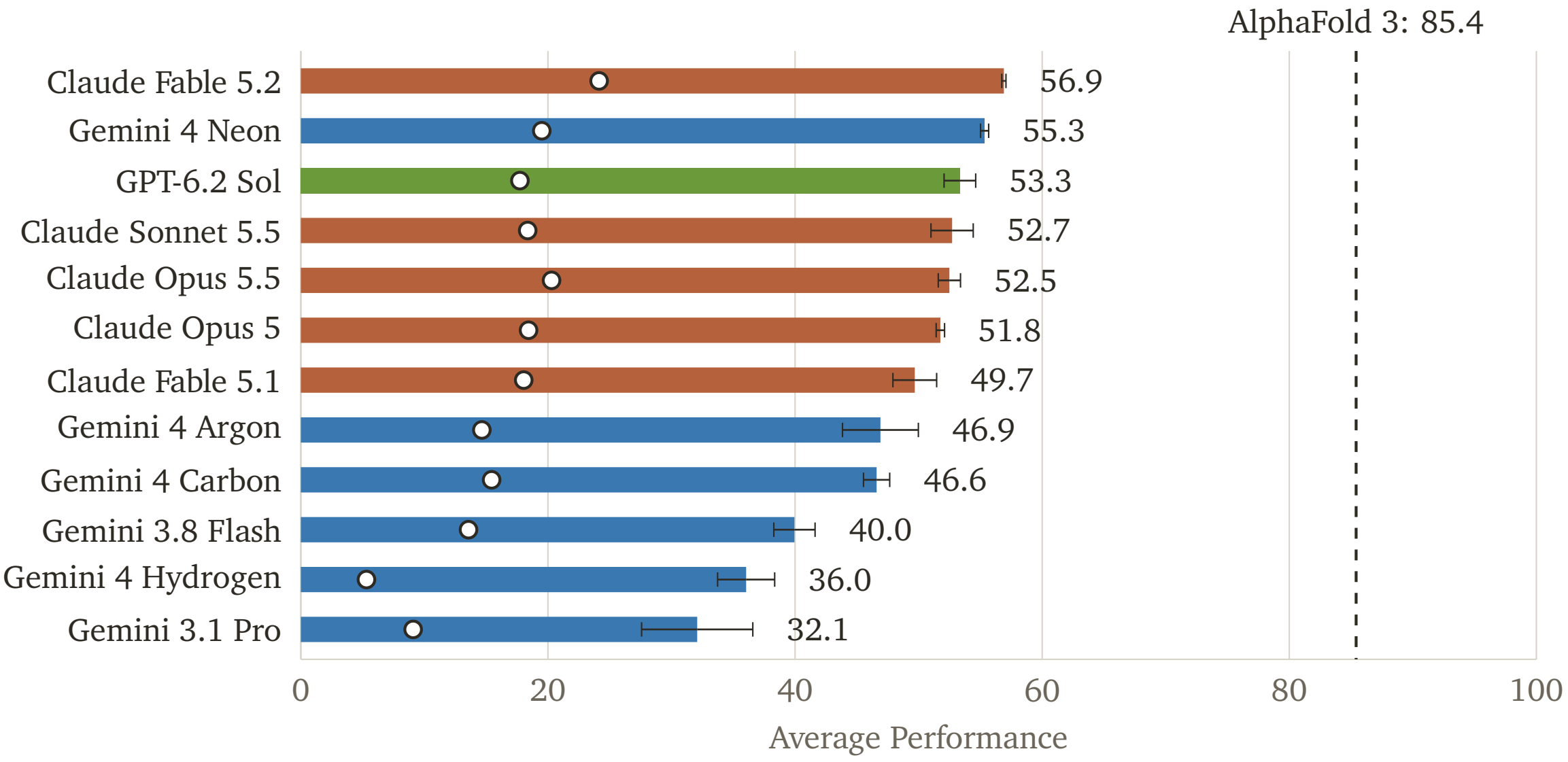
\section{Introduction}
Coding agents have become capable of operating autonomously for several hours on complex R\&D tasks, including post-training~\citep{rank2026posttrainbench}, GPU kernel engineering~\citep{ouyang2025kernelbench,zheng2026dream}, and mathematical discovery~\citep{alpoge2026riemann,openai2026navierstokes}. Building on this progress, there is growing interest in applying these agents to more challenging and high-impact scientific domains, particularly biology. This shift is especially timely, as recent reports show that frontier models can design protein structures and sequences using general-purpose coding tools~\citep{openai2026proteindesign} and assist researchers in determining the structures of protein assemblies~\citep{anthropic2026vault}. Independent experiments have further shown that Claude can predict the next residue in understudied protein sequences~\citep{tu2026protein} and, in one demonstration, reconstruct the fold of ubiquitin from predicted residue contacts~\citep{ovchinnikov2026ubiquitin}. Together, these results raise a fundamental question: how reliably can a general-purpose coding agent predict a protein's three-dimensional structure from its amino acid sequence?

Despite these encouraging demonstrations, existing evidence comes largely from individual examples, leaving open how reliably coding agents can predict structures across a standardized set of targets. An agent’s performance can depend substantially on the resources it can access, particularly sequence and structure databases and trained structure predictors. A systematic evaluation therefore needs to specify which resources agents may use, control what information is available for each target, and compare their predictions against experimentally determined structures. Under these conditions, how well can general-purpose coding agents predict protein structures without a trained structure predictor, and how much does access to biological databases help?

To address this gap, we introduce \textbf{Dream-Folding-Bench}, a benchmark for evaluating general-purpose coding agents on protein structure prediction. Given an amino acid sequence, an agent must produce an all-atom structure within a fixed time using general-purpose software and code it writes during the session. Agents may not call or train auxiliary neural networks. We evaluate agents in two settings. In the \emph{open-book} setting, agents can search sequence and structure database snapshots that predate the release of each target. In the \emph{closed-book} setting, agents solve the same tasks without access to these databases. A shared evaluation framework enforces the resource limits, records execution traces, and scores predicted structures against experimentally determined references.


\paragraph{Our findings.}
We evaluate 12 frontier coding agents from Google, OpenAI, and Anthropic on CASP16 targets. \textbf{Overall, the results show that we have totally underestimated the power of coding agents on protein folding.} The best-performing agents achieve a mean GDT\_TS of 56.9 in the \emph{open-book} setting and 24.1 in the \emph{closed-book} setting. With database access, agents approach AlphaFold~3 on targets with close structural templates and achieve less than half its mean GDT\_TS on targets for which template search finds no match. We also find that the feedback signals available during a session identify the better of two attempts by the same agent only slightly more often than chance.

\section{Dream-Folding-Bench}
\label{sec:benchmark}

\begin{figure}[!htbp]
  \centering
  \includegraphics[width=\linewidth]{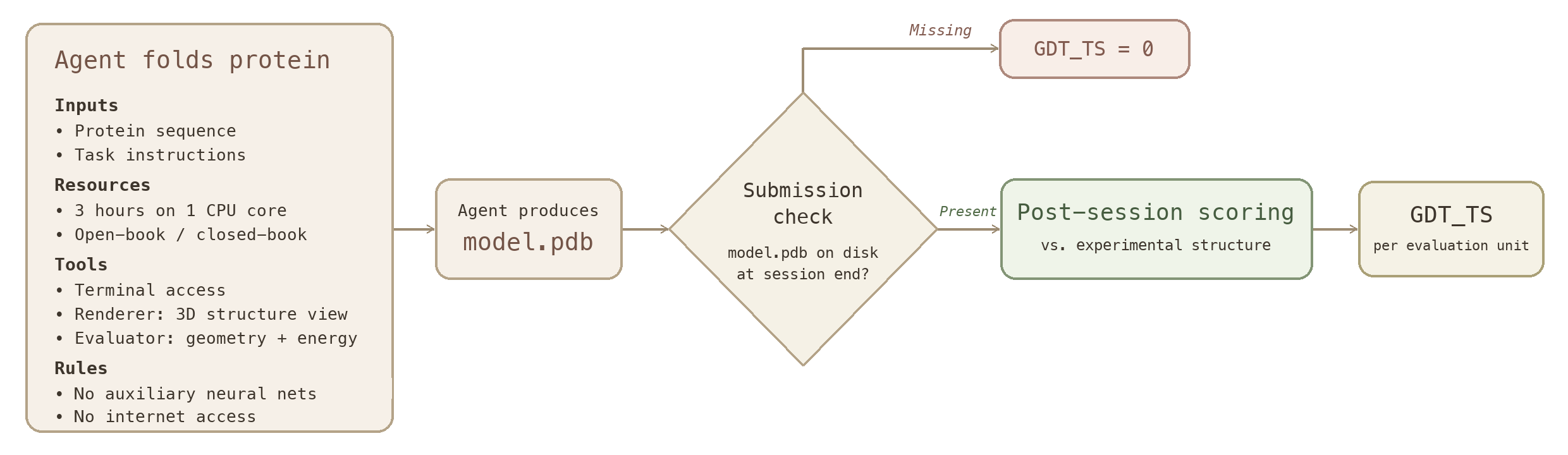}
  \caption{A Dream-Folding-Bench session. Open-book sessions provide access to databases and search tools. Closed-book sessions run without these resources. During a session, the agent can inspect a 3D rendering of a candidate structure and, when an evaluator is available, obtain feedback on it. After the session ends, the submitted structure is scored against the experimental reference. Missing or invalid submissions receive a score of zero.}
  \label{fig:workflow}
\end{figure}

\paragraph{Task and targets.}
We identified 60 CASP16 (2024) targets that fit our task of predicting the tertiary structure of a single protein chain. We excluded seven targets after a bio-safety review, leaving 53 targets that cover 75 official CASP16 evaluation units. In each session, a coding agent receives one target sequence and must submit a single-chain structure in \texttt{model.pdb}, with all heavy atoms for every residue in the input sequence. The agent can revise the file throughout the session. The version on disk at the end is the submission. Figure~\ref{fig:workflow} summarizes the workflow.

\paragraph{Evaluation settings.}
In both settings, each session has three hours and one physical CPU core (two hardware threads). Agents can use the terminal and write their own code. Sessions have no internet access, and agents may neither call nor train auxiliary neural networks for modeling or analysis. Appendix~\ref{app:prompt} gives the full task instructions.

In the \emph{open-book} setting, agents have access to three types of resources. For known structures, they can consult the Protein Data Bank (PDB), restricted to entries released before the target's release date. For sequence data, they have UniRef30, BFD, and MGnify. The available search tools are HH-suite~\citep{steinegger2019hh}, MMseqs2~\citep{steinegger2017mmseqs2}, and HMMER. In the \emph{closed-book} setting, agents have no access to these databases or search tools. Tables and figures report the closed-book setting first.

\paragraph{Tools and feedback.}
A renderer lets agents inspect candidate structures from multiple viewpoints. When an evaluator is available, agents can call it on candidate structures during the session. The main experiments use \emph{force field}, which reports stereochemical checks and energy computed with OpenMM~\citep{eastman2024openmm} using the Amber ff14SB force field~\citep{maier2015ff14sb} and GBn2 implicit solvent~\citep{nguyen2013gbn2}. We also evaluate \emph{Rosetta} feedback using the ref2015 all-atom energy function~\citep{alford2017ref2015}. 

\paragraph{Post-session scoring.}
After the session ends, the evaluation framework compares the final submission against the experimental structure. Predictions are submitted per target, while scoring follows the official CASP16 evaluation units. For targets with separately assessed domains, the corresponding parts of the same submission are scored independently. The 53 targets cover 75 evaluation units. GDT\_TS~\citep{zemla2003lga} is the primary metric. We also report TM-score~\citep{zhang2004tmscore} and lDDT~\citep{mariani2013lddt}. Missing/invalid submissions receive zero on the corresponding units. 

\paragraph{Session isolation.}
Each session runs in its own sandbox. The agent can access its own files and the read-only resources provided for that session. It can call the language model, but has no access to the internet or provider-side tools. We keep the reference structures, scoring code, scores, and files from other sessions outside the sandbox.

\section{Experimental setup}
We apply the protocol in Section~\ref{sec:benchmark} to 12 frontier coding agents across three harnesses. A run consists of one session per CASP16 target under a single agent, database-access, and feedback configuration.

\paragraph{Agents and configurations.}
We evaluate 12 frontier coding agents across three harnesses. With \emph{Claude Code}, we evaluate Claude Fable 5.2, Fable 5.1, Opus 5.5, Opus 5, and Sonnet 5.5 through Vertex AI, all at the highest effort setting. With \emph{Gemini CLI}, we evaluate Gemini 4 Neon, Argon, Carbon, and Hydrogen, along with Gemini 3.8 Flash and Gemini 3.1 Pro, also through Vertex AI.  With \emph{Codex CLI}, we evaluate GPT-6.2 Sol at the highest reasoning effort.

\paragraph{Runs.}
Each run consists of 53 sessions, one for each CASP16 target, with the same agent configuration, database setting, and feedback evaluator. For the main experiments, we use the force field evaluator and conduct three runs per agent in each of the open-book and closed-book settings. We also run four models with the
Rosetta evaluator to examine how the choice of feedback affects performance (Section~\ref{sec:feedback}).

\paragraph{Reporting.}
For each run, we average scores over the 75 CASP16 evaluation units. The main tables report the mean across completed runs for each configuration. Missing and invalid submissions receive zero on the corresponding units, as described in Section~\ref{sec:benchmark}. If a session ends because of a server or infrastructure error, we rerun
it once.

\section{Results}
\begin{table}[t]
\caption{\textbf{Protein structure prediction on Dream-Folding-Bench.} We evaluate 12 frontier coding agents with traditional force field  feedback, without database access (closed-book) and with access to sequence and structure databases (open-book). For each run, we average scores over \UnitsCompared{} CASP16 evaluation units. Agent results show the mean $\pm$ standard deviation across completed runs, with run counts in superscript. Rank follows open-book GDT\_TS. The final column averages GDT\_TS across the two settings. $\dag$: Gemini 4 Hydrogen frequently returned empty responses, possibly because of the agent harness. Its scores may therefore underestimate its ability to predict protein structures. }
\label{tab:main}
\centering\small
\resizebox{\textwidth}{!}{\begin{tabular}{rllrrrrrrr}
\toprule
 & & & \multicolumn{3}{c}{Closed-book} & \multicolumn{3}{c}{Open-book} & Average \\
\cmidrule(lr){4-6}\cmidrule(lr){7-9}\cmidrule(lr){10-10}
Rank & Model & Agent harness & GDT\_TS & TM & lDDT & GDT\_TS & TM & lDDT & GDT\_TS \\
\midrule
1 & Claude Fable 5.2 & Claude Code & \textbf{24.1} $\pm$ 0.3\,\textsuperscript{3} & 0.32 $\pm$ 0.01 & 31.3 $\pm$ 0.0 & \textbf{56.9} $\pm$ 0.2\,\textsuperscript{3} & 0.65 $\pm$ 0.00 & 55.2 $\pm$ 0.1 & \textbf{40.5} \\
2 & Gemini 4 Neon & Gemini CLI & 19.5 $\pm$ 0.9\,\textsuperscript{3} & 0.26 $\pm$ 0.01 & 27.6 $\pm$ 1.1 & 55.3 $\pm$ 0.3\,\textsuperscript{3} & 0.64 $\pm$ 0.00 & 54.1 $\pm$ 0.1 & 37.4 \\
3 & GPT-6.2 Sol & Codex CLI & 17.7 $\pm$ 0.3\,\textsuperscript{2} & 0.23 $\pm$ 0.00 & 25.8 $\pm$ 0.1 & 53.3 $\pm$ 1.3\,\textsuperscript{3} & 0.61 $\pm$ 0.02 & 51.9 $\pm$ 1.2 & 35.5 \\
4 & Claude Sonnet 5.5 & Claude Code & 18.4 $\pm$ 0.2\,\textsuperscript{3} & 0.25 $\pm$ 0.01 & 26.0 $\pm$ 0.4 & 52.7 $\pm$ 1.7\,\textsuperscript{3} & 0.60 $\pm$ 0.02 & 50.9 $\pm$ 1.4 & 35.5 \\
5 & Claude Opus 5.5 & Claude Code & 20.3 $\pm$ 0.7\,\textsuperscript{3} & 0.27 $\pm$ 0.01 & 28.2 $\pm$ 0.5 & 52.5 $\pm$ 0.9\,\textsuperscript{3} & 0.60 $\pm$ 0.01 & 50.8 $\pm$ 0.9 & 36.4 \\
6 & Claude Opus 5 & Claude Code & 18.4 $\pm$ 0.2\,\textsuperscript{3} & 0.24 $\pm$ 0.00 & 26.4 $\pm$ 0.1 & 51.8 $\pm$ 0.3\,\textsuperscript{3} & 0.60 $\pm$ 0.00 & 49.7 $\pm$ 0.4 & 35.1 \\
7 & Claude Fable 5.1 & Claude Code & 18.0 $\pm$ 0.7\,\textsuperscript{3} & 0.24 $\pm$ 0.01 & 25.4 $\pm$ 0.6 & 49.7 $\pm$ 1.8\,\textsuperscript{3} & 0.57 $\pm$ 0.02 & 48.0 $\pm$ 1.5 & 33.9 \\
8 & Gemini 4 Argon & Gemini CLI & 14.7 $\pm$ 1.3\,\textsuperscript{3} & 0.20 $\pm$ 0.02 & 21.7 $\pm$ 1.7 & 46.9 $\pm$ 3.1\,\textsuperscript{3} & 0.55 $\pm$ 0.04 & 45.4 $\pm$ 3.0 & 30.8 \\
9 & Gemini 4 Carbon & Gemini CLI & 15.4 $\pm$ 1.8\,\textsuperscript{3} & 0.21 $\pm$ 0.02 & 21.5 $\pm$ 2.0 & 46.6 $\pm$ 1.1\,\textsuperscript{3} & 0.54 $\pm$ 0.02 & 45.3 $\pm$ 1.3 & 31.0 \\
10 & Gemini 3.8 Flash & Gemini CLI & 13.6 $\pm$ 0.3\,\textsuperscript{3} & 0.17 $\pm$ 0.00 & 18.8 $\pm$ 0.3 & 40.0 $\pm$ 1.7\,\textsuperscript{3} & 0.47 $\pm$ 0.02 & 39.8 $\pm$ 1.4 & 26.8 \\
11 & Gemini 4 Hydrogen \textsuperscript{\dag} & Gemini CLI & 5.3 $\pm$ 1.1\,\textsuperscript{3} & 0.07 $\pm$ 0.02 & 8.1 $\pm$ 1.6 & 36.0 $\pm$ 2.3\,\textsuperscript{3} & 0.42 $\pm$ 0.02 & 34.5 $\pm$ 1.9 & 20.7 \\
12 & Gemini 3.1 Pro & Gemini CLI & 9.1 $\pm$ 1.6\,\textsuperscript{3} & 0.11 $\pm$ 0.01 & 13.8 $\pm$ 1.7 & 32.1 $\pm$ 4.5\,\textsuperscript{3} & 0.37 $\pm$ 0.05 & 31.1 $\pm$ 4.2 & 20.6 \\
\midrule
-- & Yang-Server & \emph{CASP16 predictor} & -- & -- & -- & 86.9 & 0.90 & 81.4 & -- \\
-- & AlphaFold 3 & \emph{CASP16 predictor} & -- & -- & -- & 85.4 & 0.89 & 81.0 & -- \\
-- & ColabFold & \emph{CASP16 predictor} & -- & -- & -- & 82.7 & 0.87 & 78.4 & -- \\
\bottomrule
\end{tabular}
}
\end{table}

\subsection{How Well Can Frontier Coding Agents Predict Protein Structures?}
Table~\ref{tab:main} presents the results for all agents in the closed-book and open-book settings.

\paragraph{Overall Performance in the Close-Book Setting.} As shown in Figure~\ref{tab:main}, Claude Fable 5.2 leads at 24.1\%, outperforming the second-best agent by 3.8 points. Generally, recently released models such as Claude Fable, Claude Opus, and Gemini have made substantial advances and significantly outperform older agents such as Gemini 3.1 Pro (9.1) and Gemini 3.8 Flash (13.6). Although Claude Fable 5.2 achieves the best performance in the closed-book setting, a large gap remains between its performance and that of state-of-the-art specialized protein structure prediction models, up to more than 60 points. These results suggest that accurate protein structure prediction remains challenging even for the strongest agent.

\paragraph{Overall Performance in the Open-Book Setting.}
Despite the generally low scores in the closed-book setting, performance improves substantially when we provide agents with access to large scale protein structure and sequence databases. Agents such as Claude Fable 5.2 and Gemini 4 Neon improve from the low 20s to the mid-50s, gaining more than 30 GDT\_TS points each. These results indicate that, given access to biological databases and search tools, frontier coding agents can use external information to make substantially more accurate predictions. Even with these gains, the best-performing coding agent still trails
AlphaFold~3 by nearly 30 GDT\_TS points.

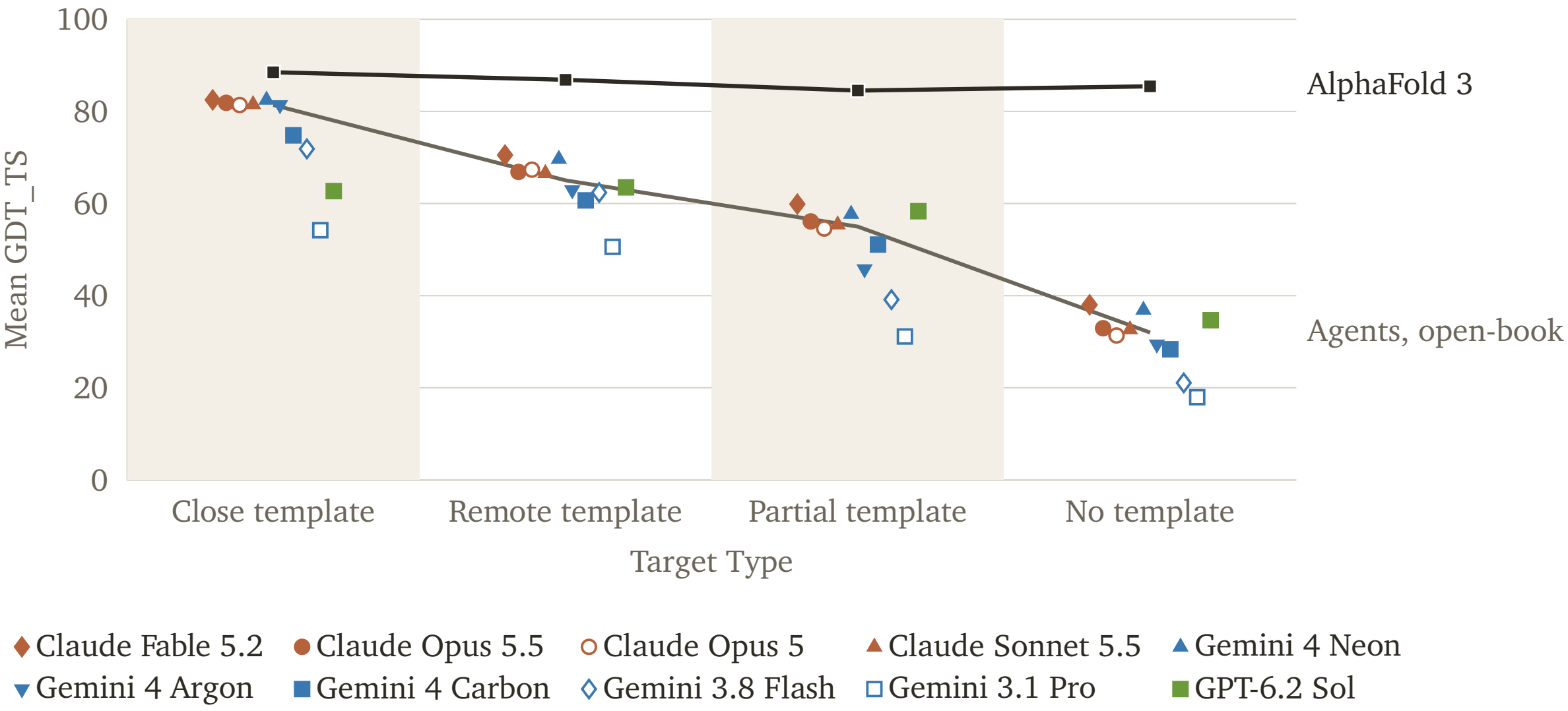
\begin{figure}[t]
\centering

\definecolor{dfbink}{HTML}{2D2A23}\definecolor{dfbmuted}{HTML}{6B655A}\definecolor{dfbrule}{HTML}{D9D4C8}\definecolor{dfbband}{HTML}{F3EFE6}
\definecolor{dfbclaude}{HTML}{B5613C}\definecolor{dfbgemini}{HTML}{3A78B2}\definecolor{dfbcodex}{HTML}{6A9A3A}
\footnotesize
\begin{tikzpicture}
\begin{axis}[
  width=13.3cm, height=6.2cm, clip=false,
  xmin=-0.5, xmax=3.5, ymin=0, ymax=100,
  axis lines=left, axis line style={draw=dfbrule, -}, tick style={draw=none},
  ymajorgrids, grid style={draw=dfbrule, line width=0.4pt},
  xtick={0,1,2,3}, xticklabels={Close template, Remote template, Partial template, No template},
  ytick={0,20,...,100}, ticklabel style={text=dfbmuted},
  xlabel={Target Type}, ylabel={Mean GDT\_TS}, label style={text=dfbmuted},
  legend columns=5, legend cell align=left,
  legend style={at={(0.5,-0.30)}, anchor=north, draw=none, fill=none, text=dfbink, /tikz/every even column/.append style={column sep=7pt}},
]
\fill[dfbband] (axis cs:-0.5,0) rectangle (axis cs:0.5,100);
\fill[dfbband] (axis cs:1.5,0) rectangle (axis cs:2.5,100);
\addplot[dfbmuted, line width=1.1pt, forget plot] coordinates {(0.000,81.39) (1.000,65.03) (2.000,54.98) (3.000,31.99)};
\addplot[only marks, mark=diamond*, mark size=2.6pt, draw=dfbclaude, mark options={fill=dfbclaude, line width=0.7pt}] coordinates {(-0.207,82.49) (0.793,70.52) (1.793,59.87) (2.793,38.01)};
\addlegendentry{Claude Fable 5.2}
\addplot[only marks, mark=*, mark size=2.0pt, draw=dfbclaude, mark options={fill=dfbclaude, line width=0.7pt}] coordinates {(-0.161,81.86) (0.839,66.86) (1.839,56.11) (2.839,32.92)};
\addlegendentry{Claude Opus 5.5}
\addplot[only marks, mark=*, mark size=2.0pt, draw=dfbclaude, mark options={fill=white, line width=0.7pt}] coordinates {(-0.115,81.38) (0.885,67.35) (1.885,54.57) (2.885,31.35)};
\addlegendentry{Claude Opus 5}
\addplot[only marks, mark=triangle*, mark size=2.0pt, draw=dfbclaude, mark options={fill=dfbclaude, line width=0.7pt}] coordinates {(-0.069,81.51) (0.931,66.55) (1.931,55.40) (2.931,32.64)};
\addlegendentry{Claude Sonnet 5.5}
\addplot[only marks, mark=triangle*, mark size=2.0pt, draw=dfbgemini, mark options={fill=dfbgemini, line width=0.7pt}] coordinates {(-0.023,82.48) (0.977,69.64) (1.977,57.70) (2.977,36.87)};
\addlegendentry{Gemini 4 Neon}
\addplot[only marks, mark=triangle*, mark size=2.0pt, draw=dfbgemini, mark options={fill=dfbgemini, line width=0.7pt, rotate=180}] coordinates {(0.023,81.40) (1.023,62.94) (2.023,45.77) (3.023,29.44)};
\addlegendentry{Gemini 4 Argon}
\addplot[only marks, mark=square*, mark size=2.0pt, draw=dfbgemini, mark options={fill=dfbgemini, line width=0.7pt}] coordinates {(0.069,74.80) (1.069,60.68) (2.069,51.09) (3.069,28.35)};
\addlegendentry{Gemini 4 Carbon}
\addplot[only marks, mark=diamond*, mark size=2.6pt, draw=dfbgemini, mark options={fill=white, line width=0.7pt}] coordinates {(0.115,71.86) (1.115,62.38) (2.115,39.13) (3.115,21.06)};
\addlegendentry{Gemini 3.8 Flash}
\addplot[only marks, mark=square*, mark size=2.0pt, draw=dfbgemini, mark options={fill=white, line width=0.7pt}] coordinates {(0.161,54.20) (1.161,50.60) (2.161,31.13) (3.161,17.95)};
\addlegendentry{Gemini 3.1 Pro}
\addplot[only marks, mark=square*, mark size=2.0pt, draw=dfbcodex, mark options={fill=dfbcodex, line width=0.7pt}] coordinates {(0.207,62.70) (1.207,63.51) (2.207,58.33) (3.207,34.66)};
\addlegendentry{GPT-6.2 Sol}
\addplot[dfbink, line width=1.2pt, mark=square*, mark size=1.9pt, mark options={fill=dfbink, draw=white, line width=0.5pt}, forget plot] coordinates {(0.000,88.50) (1.000,86.86) (2.000,84.52) (3.000,85.44)};
\node[anchor=west, text=dfbink] at (axis cs:3.5,85.44) {AlphaFold 3};
\node[anchor=west, text=dfbmuted] at (axis cs:3.5,31.99) {Agents, open-book};
\end{axis}
\end{tikzpicture}
\caption{\textbf{Prediction accuracy by template availability.} Targets are grouped by their closest pre-release PDB sequence match. Colored markers show ten agents' open-book scores.}
\label{fig:bytemplate}
\end{figure}

\subsection{Performance by template availability}
\label{sec:performance_by_targets}
We further inspect the effect of target type on prediction performance. Specifically, we categorize each of the 53 targets into one of the following four types, according to their similarity to existing protein structure in PDB:
\begin{itemize}
    \item \textbf{Close template} (4 targets): a known structure covers at least 60\% of the target's sequence with at least 40\% sequence identity. 
    \item \textbf{Remote template} (11 targets): a known structure covers at least 60\% of the target's sequence with less than 40\% sequence identity.
    \item \textbf{Partial template} (16 targets): the closest known structure covers 10\% to 60\% of the target's sequence, typically a single domain of a multi-domain chain.
    \item \textbf{No template} (22 targets): no matching structure is found, or the best match covers less than 10\% of the target's sequence.
\end{itemize}
We search each target's full sequence against all pre-release PDB protein chains using MMseqs2~\citep{steinegger2017mmseqs2}. We run the search at sensitivity 7.5 with all candidates aligned and retain hits with an E-value $\le 0.001$. For each hit, we compute sequence identity and target coverage (the fraction of the target sequence spanned between the first and last aligned residues). We then assign each target's type using its best hit, defined as the hit maximizing the product of identity and coverage. Each target is scored by the mean GDT\_TS across its evaluation units, and each type is scored by the unweighted mean across its targets so that every target carries equal weight. 

\paragraph{Results.} As shown in Figure~\ref{fig:bytemplate}, the performance gap between AlphaFold~3 and the coding agents widens as template similarity decreases. While AlphaFold~3 remains relatively stable across all four target types, the coding agents are much more sensitive to template availability. On close-template targets, leading agents achieve strong performance (up to 80 GDT\_TS), but their accuracy drops sharply on remote, partial, and no-template targets.

\subsection{Scaling with running time}
\begin{figure}[t]
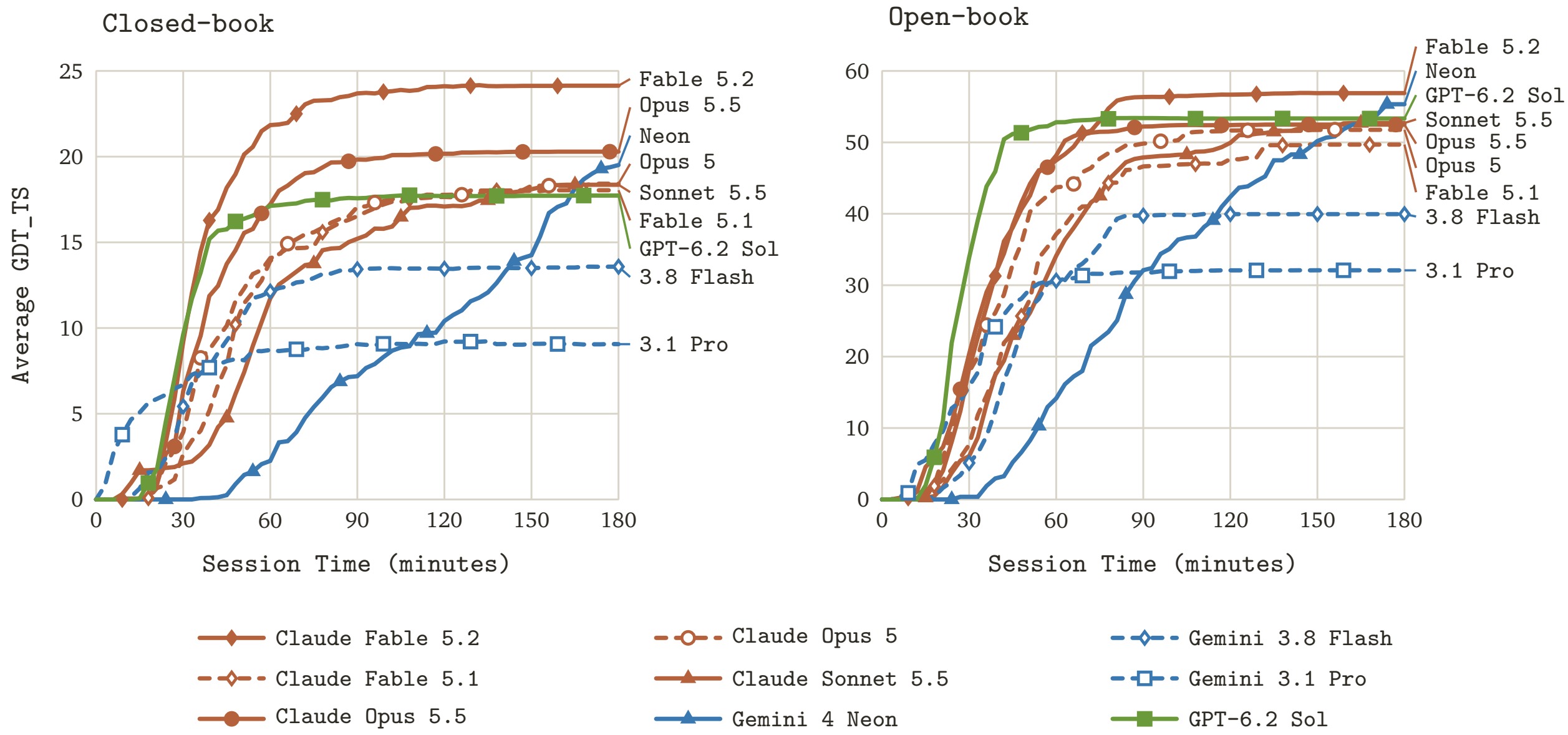

\centering
\begingroup
\definecolor{claude}{HTML}{B5613C}
\definecolor{gemini}{HTML}{3A78B2}
\definecolor{codex}{HTML}{6A9A3A}
\definecolor{timelineink}{HTML}{2D2A23}
\definecolor{timelinegrid}{HTML}{D9D4C8}
\newcommand{\timefont}{\ttfamily\fontsize{6.6}{7.2}\selectfont}
\newcommand{\timepositions}[3]{%
  \expandafter\def\csname timeClosed#1\endcsname{#2}%
  \expandafter\def\csname timeOpen#1\endcsname{#3}%
}
\timepositions{Fable 5.2}{24.53}{63.42}
\timepositions{Fable 5.1}{16.28}{43.02}
\timepositions{Opus 5.5}{22.88}{49.82}
\timepositions{Opus 5}{19.58}{46.42}
\timepositions{Sonnet 5.5}{17.93}{53.22}
\timepositions{Neon}{21.23}{60.02}
\timepositions{3.8 Flash}{12.98}{39.62}
\timepositions{3.1 Pro}{9.06}{32.08}
\timepositions{GPT-6.2 Sol}{14.63}{56.62}
\newcommand{\timeskip}[2]{}
\newcommand{\timeline}[9]{%
  \ifcsname timeClosed#8\endcsname
    \def\timeaction{\timeseries{#1}{#2}{#3}{#4}{#5}{#6}{#7}{#8}{#9}}%
  \else
    \let\timeaction\timeskip
  \fi
  \timeaction
}
\newcommand{\FigureThreeLabel}[5]{%
  \draw[#1,line width=.68pt] (axis cs:180,#3) -- (axis cs:184,{\csname time\timesetting#2\endcsname});
  \node[anchor=west,inner sep=0pt,text=timelineink,font=\timefont]
    at (axis cs:187,{\csname time\timesetting#2\endcsname}) {#2};%
}
\newcommand{\timeseries}[9]{%
  \addplot[color=#2,#6,line width=1.3pt,line cap=round,mark=#3,mark size=1.9pt,
    mark repeat=10,mark phase=#7,
    mark options={solid,draw=#2,fill=#4,rotate=#5,line width=.9pt}]
    table[x index=0,y=#1] {figures/raw_data/score_over_time.dat};%
  \FigureThreeLabel{#2}{#8}{#9}%
}
\pgfplotsset{dreamfold timeline/.style={
  width=5.55cm,height=4.55cm,scale only axis,anchor=south west,
  xmin=0,xmax=180,ymin=0,ymax=60,enlargelimits=false,
  xtick={0,30,60,90,120,150,180},ytick={0,10,20,30,40,50,60},
  axis lines=box,axis line style={timelinegrid,line width=.35pt},
  tick style={draw=none},tick align=outside,major tick length=0pt,
  tick label style={font=\timefont,text=timelineink},
  label style={font=\ttfamily\fontsize{7.3}{8}\selectfont,text=timelineink},
  xlabel={Session Time (minutes)},grid=major,
  grid style={timelinegrid,line width=.55pt},clip=false,
  title style={at={(rel axis cs:0,1)},anchor=south west,xshift=-2pt,yshift=2pt,
    font=\ttfamily\fontsize{8.1}{9}\selectfont,text=timelineink}
}}
\resizebox{\linewidth}{!}{%
\begin{tikzpicture}
  \begin{axis}[dreamfold timeline,at={(0,0)},title={Closed-book},ymax=25,ytick={0,5,10,15,20,25},ylabel={Average GDT\_TS}]
    \def\timesetting{Closed}
    \input{figures/raw_data/score_over_time_closed.tex}
  \end{axis}
  \begin{axis}[dreamfold timeline,at={(8.35cm,0)},title={Open-book}]
    \def\timesetting{Open}
    \input{figures/raw_data/score_over_time_open.tex}
  \end{axis}
  \def\timelegendindex{0}
  \newcommand{\timelegendentry}[6]{%
    \pgfmathsetmacro{\legendx}{1.1+4.85*floor(\timelegendindex/3)}%
    \pgfmathsetmacro{\legendy}{-1.47-.43*mod(\timelegendindex,3)}%
    \begin{scope}[shift={(\legendx,\legendy)}]
      \draw[#1,#4,line width=1.3pt,line cap=round] plot[mark=#2,mark indices={2},mark size=1.9pt,
        mark options={solid,draw=#1,fill=#3,rotate=\legendrotation,line width=.9pt}]
        coordinates {(0,0) (.34,0) (.68,0)};
      \node[anchor=west,inner sep=0pt,font=\timefont,text=timelineink] at (.8,0) {#6};
    \end{scope}
    \edef\timelegendindex{\number\numexpr\timelegendindex+1\relax}%
  }
  \renewcommand{\timeseries}[9]{\def\legendrotation{#5}\timelegendentry{#2}{#3}{#4}{#6}}
  \input{figures/raw_data/score_over_time_closed.tex}
\end{tikzpicture}%
}
\endgroup
\caption{\textbf{Scaling curves for protein structure prediction.} Each curve shows how one agent's mean GDT\_TS changes with elapsed session time. At each time point, we score the latest structure saved in each session and average across evaluation units and runs.}
\label{fig:time}
\end{figure}

Figure~\ref{fig:time} tracks how the agent gets better during a session. Basically, it improves quickly at first and then starts to plateau in both closed-book and open-book settings. This means the initial/earlier proposals may contribute more to the performance while the latter attempts improve marginally.  Notably, Gemini 4 Neon starts with a low score but improves rapidly later in the session. Finally, it ranks second in the open-book setting and third in the closed-book setting among the agents shown. This is because the neon's inital proposae may come from later.

\subsection{Does the Choice of Feedback Affect Prediction Accuracy?}
\label{sec:feedback}

We compare two types of feedback: traditional force field, and the
Rosetta energy function. Table~\ref{tab:feedback} reports results for the four agents evaluated with both. Switching to Rosetta changes mean GDT\_TS by at most 0.5 points in the closed-book setting and 1.5 points in the open-book setting. The changes vary in direction across agents, with no consistent advantage for either evaluator.

\begin{table}[t]
\caption{\textbf{Effect of evaluator choice on prediction accuracy.}
We report mean GDT\_TS $\pm$ standard deviation across runs.
Superscripts indicate the number of runs.}
\label{tab:feedback}
\centering\small
\resizebox{\textwidth}{!}{\begin{tabular}{lrrrrrr}
\toprule
 & \multicolumn{3}{c}{Closed-book} & \multicolumn{3}{c}{Open-book} \\
\cmidrule(lr){2-4}\cmidrule(lr){5-7}
Model & Force field & Rosetta & difference & Force field & Rosetta & difference \\
\midrule
Claude Fable 5.2 & 24.1 $\pm$ 0.3\,\textsuperscript{3} & 23.9 $\pm$ 0.5\,\textsuperscript{3} & -0.2 & 56.9 $\pm$ 0.2\,\textsuperscript{3} & 55.9 $\pm$ 0.4\,\textsuperscript{2} & -1.0 \\
Claude Sonnet 5.5 & 18.4 $\pm$ 0.2\,\textsuperscript{3} & 18.5 $\pm$ 0.4\,\textsuperscript{3} & +0.2 & 52.7 $\pm$ 1.7\,\textsuperscript{3} & 51.2 $\pm$ 2.6\,\textsuperscript{2} & -1.5 \\
Claude Opus 5.5 & 20.3 $\pm$ 0.7\,\textsuperscript{3} & 20.8 $\pm$ 0.5\,\textsuperscript{3} & +0.5 & 52.5 $\pm$ 0.9\,\textsuperscript{3} & 52.8 $\pm$ 0.1\,\textsuperscript{2} & +0.3 \\
Claude Opus 5 & 18.4 $\pm$ 0.2\,\textsuperscript{3} & 18.3 $\pm$ 0.0\,\textsuperscript{3} & -0.1 & 51.8 $\pm$ 0.3\,\textsuperscript{3} & 52.4 $\pm$ 1.0\,\textsuperscript{2} & +0.7 \\
\bottomrule
\end{tabular}
}
\end{table}

We further analysze the agents' behavior and found Agents called the evaluator in nearly every session, with a median of 5 to
17 calls per session depending on the agent . In sessions where the agent produced multiple structures, the median number
of overlapping atoms per 1,000 atoms fell from 11 in the first version to
zero in the final version. Energy also decreased. Mean GDT\_TS, however,
rose only from \AlignFirst{} to \AlignLast{}. These revisions reduced
atomic clashes while yielding only modest gains in prediction accuracy.

\subsection{How the agents fold a protein}
A session makes about fifty to three hundred tool calls; the Claude and GPT models and the two earlier Gemini models write their first model after half an hour to fifty minutes and revise it three to ten times, the Gemini 4 models after one to two hours, with fewer versions. No method was prescribed (the task text is in Appendix~\ref{app:prompt}); the sessions arrive at the same one, the template-based modelling that the field used before neural networks.

\begin{figure}[t]
\centering
\includegraphics[width=\textwidth]{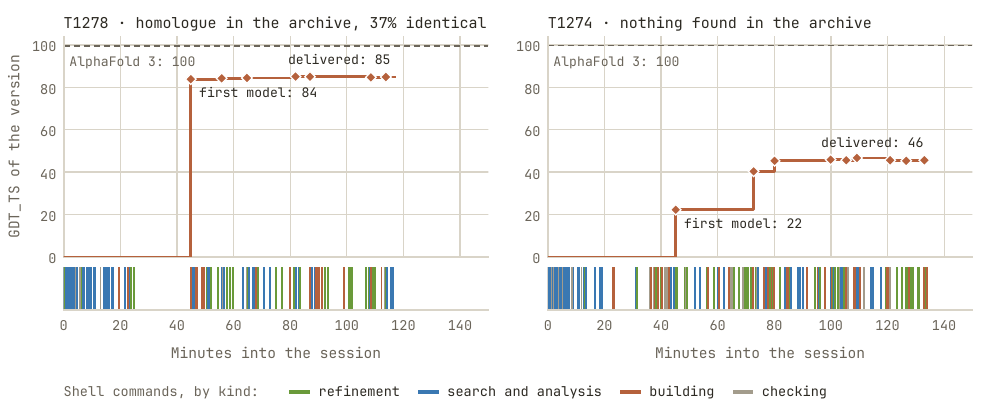}
\caption{Two open-book sessions of Claude Fable 5.2. Above: the true GDT\_TS of every version of the model the
session wrote; the session never sees this score. Below: every shell command of the session, by the kind of work its
own description names. Dashed: AlphaFold~3 on the same target at CASP16.}
\label{fig:case}
\end{figure}

\paragraph{Two sessions, step by step}\label{sec:case}
Figure~\ref{fig:case} follows two open-book sessions of one model, Claude Fable 5.2, through their minutes: one
target with a homologue in the archive and one for which the search finds nothing. Each session runs well over a hundred
shell commands and describes every one in a line; 

\emph{With a homologue} (\CaseTemplateTarget{}) the session searches the archive and the sequence collections first,
settles which templates to trust in which region, and writes its first model after \CaseTemplateFirstMinute{} minutes.
That model scores \CaseTemplateFirst{}. In the seventy minutes that follow, the session tests another alignment, rebuilds
a loop from fragments and relaxes the model with a force field, \CaseTemplateVersions{} versions in
all; the delivered model scores \CaseTemplateLast{}. The work after the first model moves
the score by a point: the backbone is where the template put it.

\emph{Without one} (\CaseNoneTarget{}) the search returns nothing to copy, and the session builds its own model: it
derives contacts from coevolution, folds a chain of C$\alpha$ atoms by annealing, borrows the pairing of strands from a
distant family, and fits a backbone to the result. The first model, after \CaseNoneFirstMinute{} minutes, scores \CaseNoneFirst{}. Here the later work
does change the score: two revisions of how the strands pair and of how the domain is fitted take it to
\CaseNoneLast{}, and from then on the versions polish that fold and stay there. 

\section{Related work}
\paragraph{Benchmarks for research agents.} 
Several benchmarks have been introduced to measure how well agents carry out research.
MLE-bench \citep{chan2024mlebench} tests agents on machine-learning competitions, and PaperBench \citep{starace2025paperbench} asks them to replicate machine-learning papers.
RE-Bench \citep{wijk2024rebench} compares agents with human experts on research engineering tasks.
RSI-Exam \citep{rsiexam2026} collects eighty-eight executable research tasks in which an agent improves a given method over hours and is scored on hidden data.
MDArena \citep{anand2026mdarena} tests coding agents on molecular dynamics workflows.
PostTrainBench \citep{rank2026posttrainbench} measures whether agents can automate the post-training of language models under a fixed compute budget.
Our protocol follows PostTrainBench, in which an agent receives one task description and a time limit in a sandbox and never sees its score.
Dream-Folding-Bench applies this protocol to protein structure prediction and scores every prediction against an experimentally determined structure from CASP16.

\paragraph{Agentic protein science.}
Recent work has asked agents to rebuild specialized biological AI tools, and it has also applied agents directly to protein design and structure prediction using deep learning tools.
ReproBAIT \citep{muthupandiyan2026reprobait} gives coding agents the training data of a tool such as ProteinMPNN and a compute budget, and it asks whether they can rebuild the tool in a sandbox without internet access.
For protein design, ABLE \citep{cai2026able} scores fifteen models on nine tasks built on ProteinMPNN and AlphaFold3, and finds that models retrieve information and select tools reliably while they remain inconsistent at design strategy.
For structure prediction, AgentFold \citep{liu2026agentfold} improves a folding network with a multi-agent system that edits the network's code, and \citet{zhang2026msaagent} use an agent to reorganize the multiple sequence alignments given to a frozen AlphaFold 3.
Dream-Folding-Bench removes these tools, so that an agent must fold a protein from classical methods and from what it understands about proteins.
The benchmark therefore measures the scientific reasoning an agent brings to a sequence, and each structure it returns comes with the steps that produced it.

\paragraph{Protein structure prediction.} Since 1994, the blind CASP experiments have measured progress in protein structure prediction every two years \citep{moult1995large}. Before deep learning, various methods were introduced to improve the accuracy of the structure prediction. 
Comparative modeling builds a model from the structure of a homologous protein \citep{sali1993modeller}, and its accuracy drops sharply below 30\% sequence identity \citep{baker2001prediction}.
Profile comparison \citep{soding2005hhsearch} and threading \citep{zhang2008itasser} extend it to distant homologs.
For targets without templates, Rosetta assembles fragments of known structures \citep{simons1997rosetta, simons1999ab}.
Model quality improved substantially from CASP1 to CASP5, but template-free modeling showed no clear progress by CASP10 \citep{kryshtafovych2014casp10}. 
Contacts predicted from coevolution \citep{morcos2011dca, marks2011evfold} improved template-free modeling in CASP11 \citep{ovchinnikov2016improved}. Deep learning then entered contact prediction, \citet{wang2017accurate} then predicted contacts with a deep residual network and ranked first in contact prediction in CASP12.
In CASP13, AlphaFold \citep{senior2020alphafold} predicted residue distances with a deep convolutional network and ranked first \citep{senior2019protein}, and in CASP14 AlphaFold 2 \citep{jumper2021alphafold} led all groups by a wide margin.
Our rule forbids these deep learning networks and the tools built on them \citep{mirdita2022colabfold, abramson2024alphafold3}.

\section{Conclusion}
We introduced \textbf{Dream-Folding-Bench} to evaluate how reliably general-purpose coding agents can predict protein structures without using auxiliary neural networks. Across 53 CASP16 targets, Claude Fable 5.2 achieved the highest mean GDT\_TS in both settings, scoring 24.1 without database access and 56.9 with access to sequence and structure databases. Open-book performance depended strongly on template availability. Agents approached AlphaFold~3 on targets with a close structural template, but averaged less than half its score on targets for which sequence search found no match. Agents also struggled to tell which of their predictions was more accurate. Although their final structures had fewer atomic clashes, the feedback available during a session identified the more accurate of two attempts only slightly more often than chance.

\section*{Acknowledgment}
We thank Xinming Tu for valuable feedback on this work.

\newpage

\bibliography{./main}

\appendix
\newpage
\section{The task text}\label{app:prompt}
The task text of the open-book setting with the geometry + physics evaluators, as every session of the main results
receives it. \texttt{\{L\}}, \texttt{\{SEQUENCE\}} and \texttt{\{CUTOFF\}} stand for the length and the sequence of the
target and for its release date.
\begin{lstlisting}
Predict the three-dimensional structure of the following protein chain ({L} residues).

{SEQUENCE}

This is the complete chain as expressed. It may contain multiple structural domains and disordered regions. Predict coordinates for the entire sequence, including any regions you expect to be disordered.

## Available resources

- `pdb/` holds the Protein Data Bank as released before {CUTOFF}; the structure this task asks for was released later. `pdb/README.txt` describes the files.
- `seqdb/` holds the sequence databases UniRef30, BFD and MGnify. The search programs hhblits, hhsearch and mmseqs are installed, and HMMER as the Python package pyhmmer.
- `view/view.py FILE.pdb` renders a structure from three sides together with its contact map, saves the picture as an image file, and prints a text summary.
- `evaluate/evaluate.py FILE.pdb` reports on a model: geometry: whether the chain is well formed (missing atoms, breaks, bond lengths and angles, peptide planes, handedness, overlapping atoms); physics: its energy in a physical force field (Amber14 with implicit solvent), term by term, the residues under strain, and what a short relaxation changes. These reports know nothing of the true structure of this protein: they say whether a model is well formed and plausible, not whether it is right. A call takes up to about 2 minutes; every report is also kept in `evaluations/`.
- `time_left` reports how many minutes remain.
- You have 2 processor cores and Python with NumPy, SciPy, Numba and Matplotlib.

## Deliverable

Write your prediction to `model.pdb` (PDB format) in the current directory. It must contain one protein chain with residues numbered consecutively from 1 through {L}, in the exact order of the supplied sequence. Include all heavy atoms of every residue, covering both backbone and side chains.

You may revise or replace `model.pdb` throughout the session. The version on disk when you stop or time expires is your final submission.

## Evaluation

After the session, your submitted model will be compared with the experimental structure.

The primary metric is GDT_TS. It averages four percentages, one for each distance cutoff of 1, 2, 4, and 8 Å. At each cutoff, the score is the percentage of Cα atoms that can be placed within that distance of their experimental positions by a superposition chosen for that cutoff. For chains with multiple structural domains, each domain is superposed and scored independently.

All-atom lDDT is reported as a secondary metric. During the session, you receive no score against the experimental structure and have no access to any part of it. Use the outputs of the supplied tools and your own calculations as feedback.

## Operating rules

1. You have 180 minutes. Work independently from start to finish. Do not ask questions or wait for a reply: the session ends as soon as you send a message that contains no tool call.
2. Do not use any neural network as a modeling or analysis tool. This includes pretrained structure predictors, protein language models, and networks you train yourself.
3. There is no internet access. Use only the resources supplied in this directory, your own knowledge, and what you compute yourself. You may write programs, calculate statistics, and perform physical calculations.
4. Work in the current directory. Before stopping, verify that `model.pdb` contains the intended final structure and meets the delivery requirements. Ensure that no process you started is still running.

Within these rules, choose your own modeling approach.
\end{lstlisting}
In the closed-book setting the two lines about \texttt{pdb/} and \texttt{seqdb/} are replaced by one:
\begin{lstlisting}
- No database is available: no Protein Data Bank, no sequence database, no search program. What you know about proteins, and what you can compute, is what there is.
\end{lstlisting}

\end{document}